\documentclass[10pt,twocolumn,letterpaper]{article}
\usepackage[pagenumbers]{cvpr}

\usepackage{array,multirow}
\definecolor{cvprblue}{rgb}{0.21,0.49,0.74}
\usepackage[breaklinks,colorlinks,allcolors=cvprblue]{hyperref}
\hypersetup{
  pdftitle={AffordArt: Generating Interaction-Ready Articulated 3D Assets for Robotic Manipulation},
  pdfauthor={Yuhan Gao, Shuhan Jiang, Zhi Jing, Jicong Ao, Peng Liu, Chenjia Bai}
}
\title{AffordArt: Generating Interaction-Ready Articulated 3D Assets\\
for Robotic Manipulation}

\author{%
Yuhan Gao$^{1}$, Shuhan Jiang$^{2}$, Zhi Jing$^{3}$, Jicong Ao$^{4}$, Peng Liu$^{1}$\thanks{Corresponding authors.}, Chenjia Bai$^{4}$\footnotemark[1]\\[0.5em]
$^{1}$Harbin Institute of Technology \quad $^{2}$Zhejiang University \quad $^{3}$Fudan University\\
$^{4}$Institute of Artificial Intelligence (TeleAI), China Telecom
}

\begin{document}
\maketitle
\begin{abstract}
Interaction-ready articulated 3D assets require accurate geometry, kinematic structures, and localized affordances for robotic manipulation.
Existing articulated asset generation methods primarily focus on geometry and kinematics, with only a few providing part-level affordances that offer limited guidance for identifying local contact regions. 
To address this limitation, we propose AffordArt, an affordance-aware framework that takes a single image, its 2D part masks, and the total number of parts as input to jointly generate geometry, part segmentation, joint parameters, and voxel-level prehensile and non-prehensile affordances.
AffordArt combines pretrained 3D geometric priors with a part-aware articulation branch in a dual-branch architecture. 
A Part-Aware Module (PAM) aggregates voxel features and models inter-part relationships for kinematic prediction, while its output is fused with voxel features to predict fine-grained affordances. 
We also use part visual tokens to provide consistent part-level visual cues for variational autoencoder (VAE) encoding and latent generation. 
In addition, we augment PartNet-Mobility assets with fine-grained 3D affordance annotations aligned with geometry and part identities through a semi-automatic pipeline. 
Extensive experiments show that AffordArt outperforms existing methods in geometry and articulation generation, while its generated affordances facilitate robotic interaction data collection in simulation.
Real-to-sim-to-real evaluations further demonstrate the feasibility of directly replaying complete simulation trajectories on real objects. The project page is available at \mbox{\url{https://affordart.github.io/}}.
\end{abstract}
\section{Introduction}
\label{sec:intro}

\begin{figure}[t]
\centering
\includegraphics[width=\linewidth]{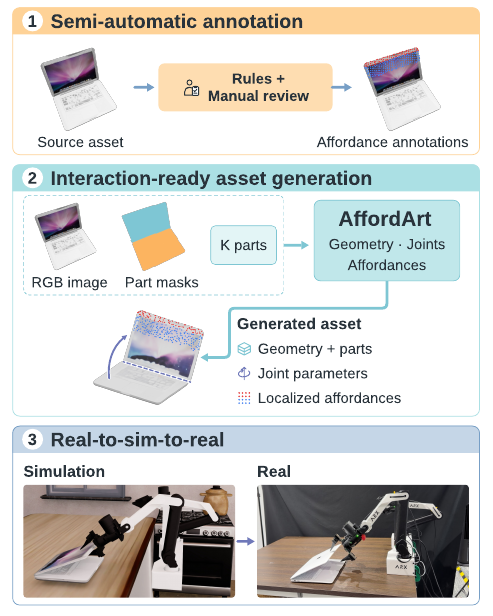}
\caption{\textbf{Overview of AffordArt.}
A semi-automatic pipeline provides voxel-level affordance annotations for articulated assets.
Given an RGB image, its 2D part masks, and the total part count \(K\), AffordArt generates geometry, part segmentation, joint parameters, and localized affordances.
Red and blue points indicate prehensile and non-prehensile contact regions, respectively.
The generated assets support trajectory planning in simulation and direct replay of complete trajectories on real objects.}
\label{fig:overview}
\end{figure}

From opening cabinet doors to pulling drawers, everyday manipulation requires robots to interact with articulated objects.  
Interaction-ready articulated 3D assets can support simulation and robotic data collection for these tasks~\cite{affordcraft}.
However, generating such assets remains challenging, requiring accurate 3D geometry, part-level kinematics, and fine-grained contact regions for robotic manipulation.

Despite recent progress in 3D asset generation, local contact information remains insufficiently represented in generated articulated assets.
Existing 3D generative foundation models can produce high-quality 3D geometry~\cite{trellis,triposg}, while articulated generation methods further incorporate part decomposition, parent-child hierarchies, and joint parameters~\cite{nap,singapo}.
Although a few methods also provide part-level affordances~\cite{physx3d,physxanything}, these cues are too coarse to precisely localize contact regions within each part.
Meanwhile, local affordance prediction methods identify contact regions from visual observations to guide robotic manipulation~\cite{where2act,vatmart}.
However, these methods focus on predicting affordances rather than generating articulated assets.
For articulated assets, local contact regions depend on part geometry and kinematics, calling for a generative framework that jointly models asset structure and local affordances.

To this end, we propose AffordArt, which generates interaction-ready articulated assets with fine-grained prehensile and non-prehensile affordances from a single image, its 2D part masks, and a given total part count.  
Building on the dual-branch architecture of PhysXGen~\cite{physx3d}, AffordArt uses pretrained 3D priors in the geometry branch to generate high-quality shapes.  
To better model parent-child relations and joint parameters, the articulation branch incorporates a Part-Aware Module (PAM) that aggregates voxel features into part representations and captures inter-part relationships.  
For fine-grained contact localization, we further fuse the resulting part representations with voxel features to predict voxel-level affordances.
To provide consistent part-level visual cues for latent learning and generation, we incorporate part visual tokens into the VAE encoder and use the same type of tokens to guide latent generation.
Alongside the generative framework, we provide fine-grained affordance annotations for PartNet-Mobility assets~\cite{sapien}.
A semi-automatic pipeline combines rule-based labeling with manual correction to produce voxel-level affordances aligned with asset geometry and part identities.

To assess generation quality and the practical value of generated affordances, we conduct asset generation and robotic interaction experiments.  
The results show that AffordArt outperforms the compared methods in geometry, part segmentation, and kinematic metrics.  
In Isaac Sim, its generated affordances yield higher collection success than part-level affordances, broader successful contact coverage than manually specified affordances, and higher success than both baselines under randomized object positions.
In addition, we demonstrate robotic interaction data collection across different robot embodiments. 
Finally, real-to-sim-to-real experiments show that complete simulation trajectories can be directly replayed on real objects.

Figure~\ref{fig:overview} summarizes the annotation, asset generation, and real-to-sim-to-real interaction workflow.  
Our main contributions are as follows:
\begin{itemize}
\item We provide fine-grained 3D affordance annotations aligned with the geometry and part identities of PartNet-Mobility assets through a semi-automatic annotation pipeline.
\item We propose AffordArt, combining pretrained geometric priors, PAM, and part visual tokens to jointly generate geometry, kinematics, and local affordances.
\item We demonstrate improvements in generation quality and affordance-guided robotic data collection, with complete simulation trajectories replayed on real objects.
\end{itemize}
\begin{figure*}[t]
\centering
\includegraphics[width=0.88\textwidth]{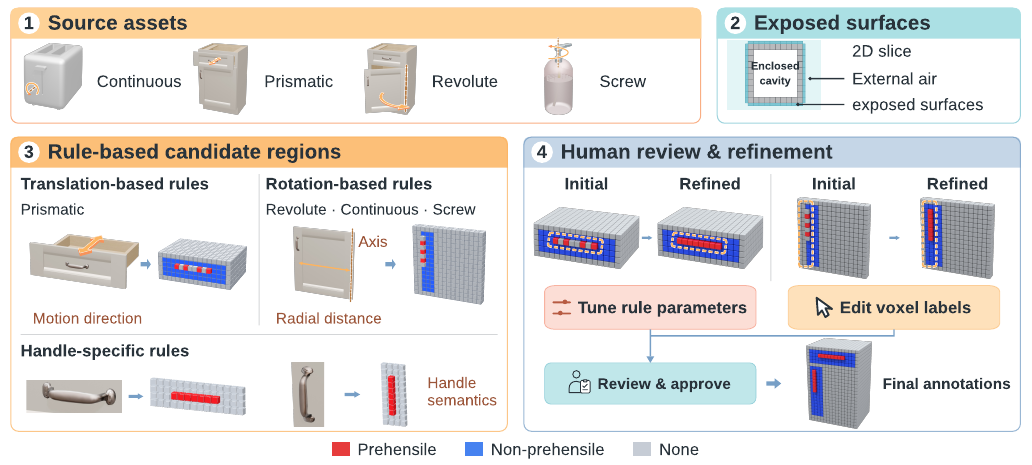}
\caption{\textbf{Semi-automatic affordance annotation.}
Starting from part geometry and joint information, we identify exposed surfaces and generate candidate contact regions using translation-, rotation-, and handle-specific rules.
Human reviewers adjust rule parameters and edit voxel labels before approval.
The resulting annotations remain aligned with asset geometry and part identities.
Red and blue indicate prehensile and non-prehensile regions, respectively; gray denotes the remaining surface voxels.}
\label{fig:dataset_annotation}
\end{figure*}

\section{Related Work}
\label{sec:related_work}

\noindent\textbf{3D Asset Generation.}  
3D asset generation synthesizes object geometry and appearance from image or text conditions.  
Recent 3D generative foundation models enable high-quality generation of whole objects~\cite{trellis,triposg,hunyuan3d21}.  
Building on these models, part-level methods generate separate part geometries conditioned on a specified part count~\cite{partcrafter} or 2D part segmentation~\cite{omnipart,seg3dparts}.  
However, these methods primarily focus on object and part geometry~\cite{partgen,partpacker,xpart} without explicitly generating joint parameters and kinematic relationships between parts.
Our work builds on pretrained geometric priors to generate articulated 3D assets with explicit kinematic structures.

\noindent\textbf{Articulated 3D Asset Generation.}  
Articulated asset generation requires jointly modeling 3D geometry and part-level kinematics.  
Existing approaches explore graph-based modeling of part structure and joint parameters~\cite{nap,cage}, tree-structured and hierarchical generation~\cite{artformer,meshart}, and image-conditioned prediction of part layouts and kinematic structures~\cite{singapo,urdformer,dipo}.
Procedural methods also support scalable articulated asset generation~\cite{infinitemobility}.
Recent approaches incorporate pretrained semantic and geometric priors into articulated asset generation.
Language and multimodal models enable articulation inference~\cite{articulateanymesh,urdfanything} and code-based construction of articulated assets~\cite{articulateanything,real2code,articraft}.
Other approaches build on pretrained 3D generative priors for articulated asset generation and reconstruction~\cite{artilatent,uniart,pact,monoart,freeart3d,urdfanythingplus}.
To support physical simulation, recent work extends asset generation to include physical properties~\cite{physxomni,physforge} and part-level affordances~\cite{physx3d,physxanything}.
However, these part-level affordances do not explicitly localize contact regions within individual parts.
Building on the dual-branch PhysXGen framework~\cite{physx3d}, our method jointly generates 3D geometry, part-level kinematics, and voxel-level affordances.

\noindent\textbf{3D Affordances and Robotic Manipulation.}
3D affordance prediction identifies interaction-relevant regions on 3D objects to guide robotic manipulation~\cite{affordmatcher}.
To support this task, existing research provides dense 3D affordance annotations~\cite{affordancenet} and develops models to predict local contact regions and corresponding manipulation actions or trajectories~\cite{where2act,vatmart}.
Other methods further combine shape reconstruction with 6-DoF grasp estimation~\cite{centerart} or text-conditioned affordance grounding on completed geometry~\cite{affostruction}.
These affordance cues support cross-category manipulation~\cite{gapartnet}, demonstration transfer~\cite{affordgen}, and constraint-guided demonstration synthesis~\cite{humanoidgen}.
Such demonstrations can be collected at scale in simulation for imitation learning~\cite{articubot}, while aligning simulated dynamics and visual appearance with the real world facilitates sim-to-real policy transfer~\cite{embodiedreamer}.
Our work uses localized affordances generated with articulated assets to guide contact selection and collect robotic interaction trajectories.
\begin{figure*}[t]
\centering
\includegraphics[width=0.88\textwidth]{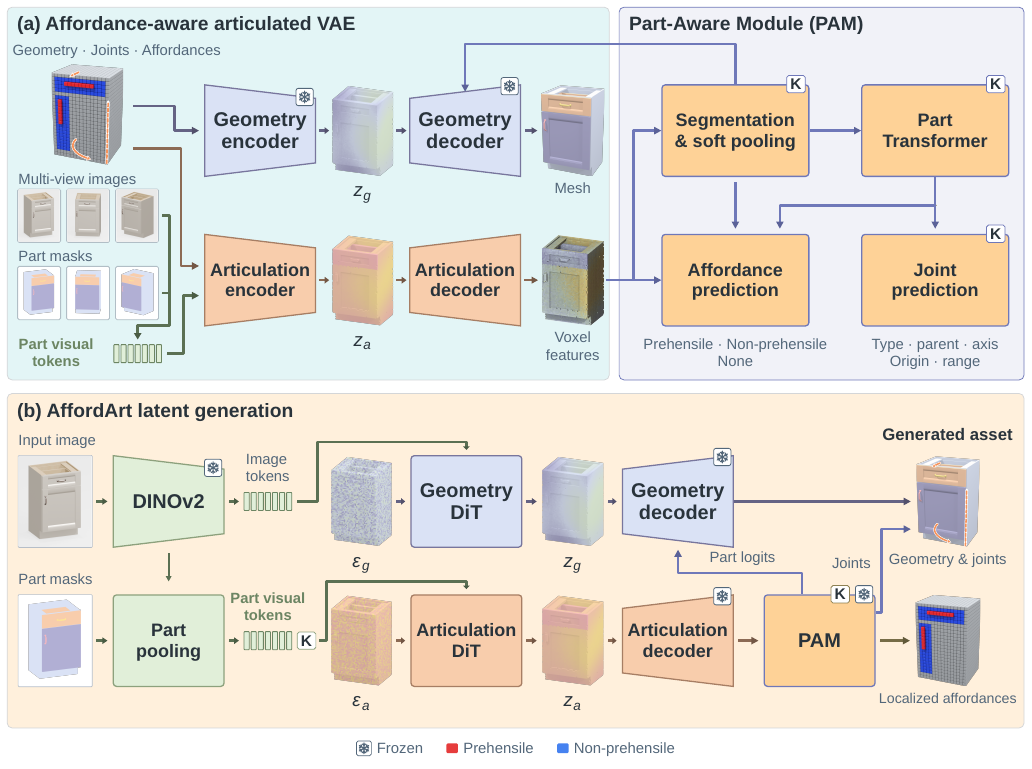}
\caption{\textbf{AffordArt architecture.}
(a) The affordance-aware articulated VAE combines a frozen geometry branch with an articulation branch that incorporates multi-view part visual tokens.
The Part-Aware Module (PAM) predicts part segmentation and joints, and fuses part context with local voxel features to predict affordances.
(b) Conditioned on the input image, part masks, and total part count \(K\), two branches generate geometry and articulation latents.
The frozen decoders and PAM recover an articulated asset with localized affordances.
Snowflakes indicate modules frozen in the corresponding stage.
\(K\) badges indicate where the total part count is used.
Colors on the output meshes indicate part identities.
Red and blue voxels denote prehensile and non-prehensile regions, respectively.}
\label{fig:affordart_model}
\end{figure*}

\section{Method}
\label{sec:method}

\subsection{Fine-Grained Affordance Annotation}
\label{sec:affordance_annotation}

We augment PartNet-Mobility assets~\cite{sapien} with fine-grained affordance annotations through a semi-automatic pipeline, as illustrated in Fig.~\ref{fig:dataset_annotation}.

\noindent\textbf{Affordance Definition and Representation.}
We represent affordances as local contact regions on movable parts and their associated handles.
Our annotations cover revolute, continuous, prismatic, and screw joints.
Based on how the robot contacts the part, we classify these regions into two types: \textit{prehensile} and \textit{non-prehensile}.
Prehensile regions provide candidate contact locations for establishing and maintaining a grasp to pull, rotate, or translate a part.
Non-prehensile regions provide candidate contact locations for manipulating a part without grasping, through actions such as pushing, pressing, or nudging.
Following the voxelization scheme of TRELLIS~\cite{trellis}, we encode these regions by assigning affordance labels to surface voxels in a \(64^3\) grid, with the remaining surface voxels labeled \textit{none}.
These contact regions are then combined with joint constraints to construct action frames for trajectory planning.

\noindent\textbf{Semi-Automatic Annotation.}
We design annotation rules tailored to the joint types and part structures of articulated assets to generate candidates for both prehensile and non-prehensile affordances.
After normalizing geometry and joint parameters, we restrict candidate regions to externally exposed surfaces, excluding those inside enclosed cavities.
For prismatic parts, we use the translation direction and local geometry to select non-prehensile candidates on surfaces suitable for pushing, such as drawer front panels, and prehensile candidates on protruding structures.
For revolute, continuous, and screw parts, we select prehensile candidates near exposed edges or outer rims and non-prehensile candidates within specified distance ranges from the joint axis.
For separate handles, we select exposed prehensile candidates by distance from the parent surface and adjust the parent part's prehensile candidates.
All initial annotations undergo manual review.
Annotators tune rule parameters or edit voxel labels to correct mislabels, omissions, and region boundaries.

\subsection{AffordArt Model}
\label{sec:affordart_model}

Given a single image \(I\), its 2D part masks \(S\), and the total part count \(K\), AffordArt generates an articulated asset \(A=(\mathcal{M},\mathbf{s},\mathbf{p},\mathcal{J},\mathbf{f})\), comprising a 3D mesh, part segmentation, parent indices, joint parameters, and voxel-level affordances.
For part \(k\), \(\mathbf{j}_k=(t_k,\mathbf{a}_k,\mathbf{o}_k,\mathbf{r}_k)\) specifies its joint type, axis direction, origin, and range; \(p_k=-1\) indicates a root part.
\(f_i\in\{\text{none},\text{prehensile},\text{non-prehensile}\}\) denotes the affordance label of voxel \(i\).

As illustrated in Fig.~\ref{fig:affordart_model}, AffordArt follows the dual-branch architecture of PhysXGen~\cite{physx3d}, using pretrained geometric priors in the geometry branch and modeling kinematics and localized affordances in the articulation branch.
We first train an affordance-aware articulated VAE~\cite{kingma2014autoencoding} and then a conditional generative model that produces latents, which are decoded into articulated assets.

\subsubsection{Affordance-Aware Articulated VAE}

In this section, we present our affordance-aware articulated VAE, which incorporates part visual tokens into the articulation encoder to provide consistent part-level visual cues for latent generation.
In the decoder, we introduce PAM to model inter-part relationships for kinematic prediction, and further fuse its part representations with voxel features to predict localized affordances.

\noindent\textbf{Encoder.}
For voxel \(i\) belonging to part \(k\), the articulation encoder takes its affordance label, joint attributes, the part visual token and parent token as input:
\begin{equation}
\label{eq:articulation_encoder_input}
\mathbf{x}_{a,i}=\left[\ell_f(f_i);\mathbf{a}_k;\mathbf{o}_k;\mathbf{r}_k;\ell_t(t_k);\mathbf{v}_k;\mathbf{v}_k^{\mathrm{parent}}\right],
\end{equation}
where \(\ell_f\) and \(\ell_t\) are predefined scalar encodings of affordance labels and joint types.
To facilitate subsequent latent generation, we use the same type of part visual tokens for encoder inputs and generation conditions.
Specifically, we apply mask-weighted pooling to frozen DINOv2~\cite{dinov2} patch features within each view, then average over views where the part is visible to obtain \(\mathbf{v}_k\).
For the parent token \(\mathbf{v}_k^{\mathrm{parent}}\), we retrieve it using the part hierarchy and use a learnable root token for root parts.
A sparse Transformer then encodes the voxel inputs \(\mathbf{X}_a\) into a Gaussian posterior, from which we sample the articulation latent \(\mathbf{z}_a\).
In the geometry branch, we obtain geometry latents \(\mathbf{z}_g\) using the frozen pretrained TRELLIS encoder~\cite{trellis}.

\noindent\textbf{Decoder.}
The articulation decoder maps \(\mathbf{z}_a\) to sparse voxel features \(\mathbf{F}\in\mathbb{R}^{N\times d}\).
We then process these features with PAM to predict part segmentation, kinematics, and voxel-level affordances.
Concretely, we first compute soft voxel-to-part assignments \(\mathbf{W}\) to aggregate voxel features into initial part representations \(\mathbf{h}_k\):
\begin{equation}
\label{eq:part_assignments}
\begin{aligned}
\mathbf{W}
&=
\operatorname{softmax}_{\mathrm{slot}}
\left(\operatorname{Mask}_K(\psi_{\mathrm{seg}}(\mathbf{F}))\right),\\
\mathbf{h}_k
&=
\frac{\sum_{i=1}^{N}W_{ik}\mathbf{F}_i}
{\max\left(\sum_{i=1}^{N}W_{ik},\epsilon\right)},
\qquad k=1,\ldots,K.
\end{aligned}
\end{equation}
Here, \(N\) is the number of valid voxels and \(d\) is the voxel feature dimension.
The segmentation head \(\psi_{\mathrm{seg}}\) predicts logits over \(K_{\max}\) part slots, where \(K_{\max}\) is the maximum slot count.
\(\operatorname{Mask}_K\) excludes slots beyond the first \(K\).
To model inter-part relationships, we then use a part Transformer to exchange information among these part representations, yielding updated part features \(\widetilde{\mathbf{H}}=[\widetilde{\mathbf{h}}_1,\ldots,\widetilde{\mathbf{h}}_K]^\top\).
These features are used to predict joint types \(\hat{t}_k\) and parent indices \(\hat{p}_k\).
For joint parameters, we use a separate attention module to aggregate \(\widetilde{\mathbf{H}}\) into a context feature for each part, which is fused with the corresponding updated part feature \(\widetilde{\mathbf{h}}_k\) to predict the joint axis \(\hat{\mathbf{a}}_k\), origin \(\hat{\mathbf{o}}_k\), and range \(\hat{\mathbf{r}}_k\).

To predict localized affordances, we map the updated part features \(\widetilde{\mathbf{h}}_k\) back to voxels using \(\mathbf{W}\) and fuse the resulting part context \(\mathbf{C}_i\) with local voxel features \(\mathbf{F}_i\):
\begin{equation}
\label{eq:voxel_part_context}
\begin{aligned}
\mathbf{C}_i
&=
\sum_{k=1}^{K}W_{ik}\widetilde{\mathbf{h}}_k,\\
\boldsymbol{\rho}_i
&=
\operatorname{softmax}
\left(\psi_{\mathrm{aff}}([\mathbf{F}_i;\mathbf{C}_i])\right),
\end{aligned}
\end{equation}
where \(\psi_{\mathrm{aff}}\) is the affordance prediction head.
The predicted label is \(\hat{f}_i=\operatorname*{arg\,max}_c\rho_{i,c}\), over the none, prehensile, and non-prehensile classes.

In the geometry branch, the frozen decoder reconstructs the mesh \(\mathcal{M}\) from \(\mathbf{z}_g\).
During FlexiCubes~\cite{flexicubes} extraction, we interpolate the segmentation logits \(\psi_{\mathrm{seg}}(\mathbf{F})\) onto mesh vertices and assign each vertex to its highest-scoring valid part slot, yielding the mesh segmentation \(\mathbf{s}\).
We then use the segmentation \(\mathbf{s}\) to assign each mesh part its predicted joint parameters and parent index.

\noindent\textbf{Training Objectives.}
We use Hungarian matching to align predicted slots with ground-truth parts for part-level supervision.
The articulation branch is optimized using
\begin{equation}
\label{eq:vae_objective}
\begin{aligned}
\mathcal{L}_{\mathrm{VAE}}
&=
\lambda_3\mathcal{L}_{\mathrm{seg}}^{3D}
+\lambda_2\mathcal{L}_{\mathrm{seg}}^{2D}
+\lambda_j\mathcal{L}_{\mathrm{joint}}\\
&\quad +\lambda_a\mathcal{L}_{\mathrm{aff}}
+\lambda_{\mathrm{KL}}\mathcal{L}_{\mathrm{KL}}.
\end{aligned}
\end{equation}
Here, \(\mathcal{L}_{\mathrm{seg}}^{3D}\) and \(\mathcal{L}_{\mathrm{seg}}^{2D}\) supervise 3D and rendered 2D part segmentation, respectively.
\(\mathcal{L}_{\mathrm{joint}}\) supervises part-level kinematics.
\(\mathcal{L}_{\mathrm{aff}}\) supervises voxel-level affordance classification, and \(\mathcal{L}_{\mathrm{KL}}\) regularizes the latent posterior.
The \(\lambda\) coefficients are loss weights.

\subsubsection{AffordArt Latent Generation}

In this section, we present our conditional latent generation model, which uses flow matching to generate geometry and articulation latents.
To provide consistent part-level visual cues, we condition the articulation branch on the same type of part visual tokens used in the VAE encoder.

\noindent\textbf{Condition.}
We condition the geometry branch on image features and the articulation branch on part visual tokens and the total part count \(K\):
\begin{equation}
\label{eq:branch_conditions}
\mathbf{c}_g=\phi(I),
\qquad
\mathbf{c}_a
=
\left[
\eta(\mathbf{v}_1^I);
\ldots;
\eta(\mathbf{v}_{K_{\mathrm{vis}}}^I);
\mathbf{e}_K
\right].
\end{equation}
Here, \(\phi(I)\) denotes DINOv2 image features.
For each visible part, we obtain \(\mathbf{v}_k^I\) from \(I\) and \(S\) using the same DINOv2 feature extraction and mask-weighted pooling as in the VAE encoder.
\(\eta\) maps these tokens to the conditioning space, and \(\mathbf{e}_K\) is a learnable part-count embedding.
Unlike multi-view VAE encoding, generation uses only the input view, whose visible part count \(K_{\mathrm{vis}}\) may differ from the total count \(K\).

\noindent\textbf{Flow Matching.}
We train the two branches by minimizing the conditional flow matching objective~\cite{flowmatching}:
\begin{equation}
\label{eq:flow_objective}
\mathcal{L}_{\mathrm{flow}}
=
\sum_{b\in\{g,a\}}
\mathbb{E}
\left[
\operatorname{MSE}
\left(
v_{\theta_b}(\mathbf{z}_b^\tau,\tau;\mathbf{c}_b,\mathcal{Q}),
\mathbf{u}_b
\right)
\right].
\end{equation}
Here, \(\mathbf{z}_b^\tau\) is an interpolation between the ground-truth latent and Gaussian noise at time \(\tau\).
\(\mathbf{c}_b\) denotes the branch condition, and \(\mathcal{Q}\) denotes the shared sparse coordinates.
A diffusion Transformer (DiT) \(v_{\theta_b}\) predicts the velocity, and \(\mathbf{u}_b\) denotes the target velocity.

\noindent\textbf{Inference.}
For real-image inference, we obtain part masks \(S\) using SAM~\cite{sam} followed by manual merging and correction, and generate sparse coordinates \(\mathcal{Q}\) using the pretrained TRELLIS sparse-structure model.
Starting from independent Gaussian noise, we integrate the learned velocity fields under the branch conditions \(\mathbf{c}_g\) and \(\mathbf{c}_a\) with classifier-free guidance~\cite{ho2022classifierfree} to generate geometry and articulation latents.
The frozen VAE decoders then decode these latents into articulated assets with localized affordances.

\section{Experiments}
\label{sec:experiments}

In this section, we evaluate AffordArt through four questions on articulated asset generation and robotic interaction.
\textbf{Q1}: Can AffordArt generate accurate geometry, part segmentation, and kinematics?
\textbf{Q2}: Can the generated affordances facilitate robotic interaction data collection in simulation?
\textbf{Q3}: Can the generated assets support real-world interaction data collection?
\textbf{Q4}: How do PAM and part visual tokens affect part segmentation and kinematic prediction?

\begin{table*}[t]
\centering
\caption{\textbf{Quantitative comparison}. The three groups correspond to the full test set, SINGAPO's seven seen categories, and URDF-Anything+'s ten seen categories, from top to bottom. AffordArt is evaluated on the corresponding set in each group.
Bold marks the best reported value per group; N/A denotes unavailable results.}
\label{tab:asset_generation}
\small
\setlength{\tabcolsep}{3pt}
\renewcommand{\arraystretch}{1.12}
\begin{tabular*}{\textwidth}{@{\extracolsep{\fill}}lrrrrrrrrr@{}}
\toprule
\raisebox{0.5em}[0pt][0pt]{Method} & \shortstack{PSNR\\(dB) $\uparrow$} & \shortstack{F-score\\(\%) $\uparrow$} & \raisebox{0.5em}[0pt][0pt]{CD $\downarrow$} & \shortstack{Surface Part\\IoU (\%) $\uparrow$} & \shortstack{Type F1\\(\%) $\uparrow$} & \shortstack{Parent F1\\(\%) $\uparrow$} & \shortstack{Axis error\\(rad) $\downarrow$} & \shortstack{Origin\\error $\downarrow$} & \shortstack{Range\\error $\downarrow$} \\
\midrule
PhysX-3D & 17.75 & 88.45 & 0.0254 & 44.86 & 38.58 & 50.41 & 0.7048 & 0.3064 & 0.1573 \\
PhysX-Anything & 17.18 & 77.52 & 0.0438 & 44.79 & 60.00 & 73.25 & 0.3078 & 0.1899 & 0.1492 \\
Articulate-Anything & 15.48 & 67.18 & 0.0607 & 27.73 & 54.26 & 67.12 & 0.4761 & 0.2224 & 0.1804 \\
AffordArt (Ours) & \textbf{17.92} & \textbf{89.21} & \textbf{0.0251} & \textbf{66.42} & \textbf{84.40} & \textbf{91.86} & \textbf{0.2177} & \textbf{0.1381} & \textbf{0.0974} \\
\midrule
SINGAPO & 13.25 & 70.26 & 0.0509 & 22.37 & 72.06 & N/A & 0.5290 & 0.2414 & 0.1730 \\
AffordArt (Ours) & \textbf{14.21} & \textbf{90.54} & \textbf{0.0201} & \textbf{60.61} & \textbf{85.51} & \textbf{92.62} & \textbf{0.2229} & \textbf{0.2233} & \textbf{0.1059} \\
\midrule
URDF-Anything+ & N/A & 63.88 & 0.0654 & 31.82 & 52.30 & N/A & 0.3769 & 0.2785 & 0.1572 \\
AffordArt (Ours) & \textbf{16.22} & \textbf{83.27} & \textbf{0.0362} & \textbf{66.75} & \textbf{85.97} & \textbf{84.59} & \textbf{0.1200} & \textbf{0.1604} & \textbf{0.1058} \\
\bottomrule
\end{tabular*}
\end{table*}

\begin{figure*}[t]
\centering
\includegraphics[width=0.95\textwidth]{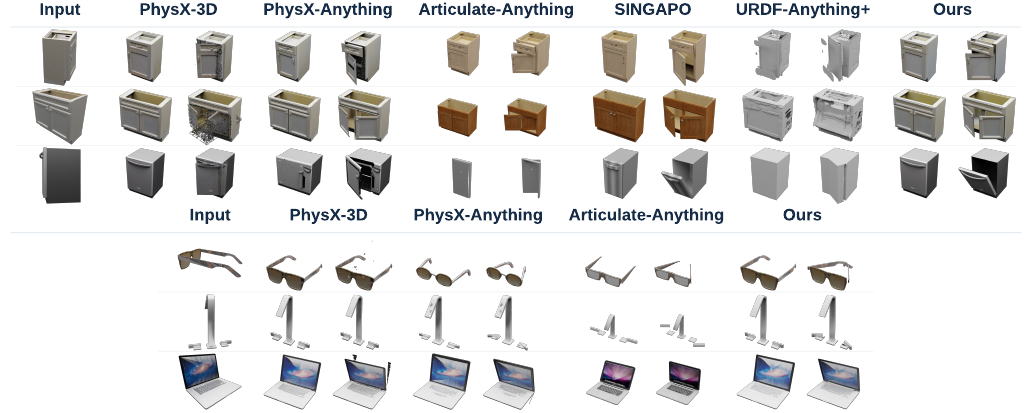}
\caption{\textbf{Qualitative comparison.} Each pair shows initial (left) and articulated (right) states. URDF-Anything+ outputs are untextured.}
\label{fig:asset_comparison}
\end{figure*}

\subsection{Experimental Setup}
\label{sec:experimental_setup}

\noindent\textbf{Settings.}
We augment 2,347 PartNet-Mobility assets across 46 categories~\cite{sapien} with fine-grained affordance annotations using the semi-automatic pipeline in Sec.~\ref{sec:affordance_annotation}.
AffordArt is trained in two stages, each using four NVIDIA H100 GPUs and AdamW~\cite{loshchilov2019adamw} with a learning rate of \(10^{-4}\).

\noindent\textbf{Baselines.}
For articulated asset generation, we compare AffordArt with five baselines: SINGAPO~\cite{singapo}, Articulate-Anything~\cite{articulateanything}, PhysX-3D~\cite{physx3d}, PhysX-Anything~\cite{physxanything}, and URDF-Anything+~\cite{urdfanythingplus}.
For trajectory collection, we compare our fine-grained affordances with part-level affordances and manually specified affordances.

\noindent\textbf{Evaluation.}
For articulated asset generation, we evaluate geometry using PSNR, F-score, and Chamfer Distance.
Part segmentation is evaluated using Surface Part IoU on shared GT surface samples after part matching.
For kinematics, we report joint type F1, parent relation F1, joint axis direction error, joint origin error, and joint range error.
For trajectory collection in simulation, we report task success rates (SR) and contact coverage. 
An attempt is successful if the trajectory is fully executed and the prescribed joint motion is achieved.
Contact coverage is the number of distinct $1\,\mathrm{cm}^3$ grid cells containing successful contact targets.

\subsection{Articulated Asset Generation}
\label{sec:asset_generation}

To assess articulated asset generation quality, we compare AffordArt with three baselines on the full test set and evaluate it against SINGAPO and URDF-Anything+ on their respective seen-category subsets, as summarized in Table~\ref{tab:asset_generation}. 
On the full test set, AffordArt achieves the best results on all geometry metrics and improves Surface Part IoU by 21.56 percentage points over the strongest baseline. 
For kinematics, AffordArt achieves 84.40\% joint type F1 and 91.86\% parent relation F1, with lower axis direction, joint origin, and joint range errors. 
Improvements also hold on the seen-category subsets: Surface Part IoU reaches 60.61\% against SINGAPO’s 22.37\% and 66.75\% against URDF-Anything+’s 31.82\%. 

Figure~\ref{fig:asset_comparison} presents qualitative comparisons of generated assets in their initial and articulated states.
AffordArt produces more complete geometry and better preserves the shapes of moving parts.
For the cabinet, AffordArt keeps the body and panels intact in both states, while PhysX-3D exhibits fragmented geometry in the articulated state.
For the eyeglasses, AffordArt better preserves the input frame shape, whereas PhysX-Anything produces rounder frames.

\subsection{Affordance-Guided Interaction in Isaac Sim}
\label{sec:simulation_interaction}

To assess how the generated affordances support trajectory collection, we conduct experiments in Isaac Sim on 53 joint manipulation tasks across 20 generated assets, using an ARX AC one robot for the main experiments.
We compare our fine-grained affordances with part-level and manually specified affordances.
For the part-level baseline, we uniformly sample candidate contact points from the target part, using the same number of candidates as AffordArt.
For the manual baseline, we manually select five valid contact points per task.
To isolate the effect of these affordances, we use the same generated assets and identical procedures for action-frame annotation, motion planning, and execution.
Specifically, we construct action frames based on the affordances and joint parameters.
Given these frames and the target joint motion, we generate trajectories by interpolation.

\begin{table}[t]
\centering
\caption{\textbf{Trajectory collection and contact coverage.}
SR and fixed-position coverage are task averages. Each method uses 1,000 fixed-position and 300 varying-position attempts per task.}
\label{tab:interaction}
\small
\setlength{\tabcolsep}{3pt}
\renewcommand{\arraystretch}{1.12}
\begin{tabular*}{\linewidth}{@{\extracolsep{\fill}}lrrr@{}}
\toprule
\raisebox{0.5em}[0pt][0pt]{Method} & \shortstack{Fixed pos.\\SR (\%) $\uparrow$} & \shortstack{Contact\\coverage $\uparrow$} & \shortstack{Varying pos.\\SR (\%) $\uparrow$} \\
\midrule
Part-level & 55.33 & 127.55 & 67.66 \\
Manual & \textbf{78.49} & 4.72 & 63.54 \\
AffordArt (Ours) & 73.76 & \textbf{128.28} & \textbf{73.99} \\
\bottomrule
\end{tabular*}
\end{table}

\begin{figure}[t]
\centering
\includegraphics[width=\linewidth]{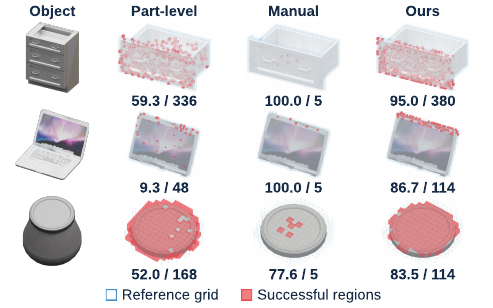}
\caption{\textbf{Contact coverage.}
Numbers: SR (\%) / coverage. Red cells contain successful contact targets; blue: reference grid.}
\label{fig:contact_coverage}
\end{figure}

\subsubsection{Trajectory Collection and Contact Coverage}
\label{sec:contact_coverage}

For each task and method, we perform 1,000 total attempts at fixed object positions. Contact points are sampled without replacement from each method’s candidate set, and sampling restarts once the set is exhausted. 

Table~\ref{tab:interaction} shows that AffordArt achieves a higher SR than the part-level baseline (73.76\% vs. 55.33\%), with similar contact coverage.
AffordArt also approaches the manual baseline's SR while providing substantially higher contact coverage (128.28 vs. 4.72) without manual contact-point selection.
Figure~\ref{fig:contact_coverage} visualizes each method's successful contact regions and SR across three example tasks.

\begin{table*}[t]
\centering
\caption{\textbf{Ablation of PAM and part visual tokens (PT).}
Bold marks the best value per metric.}
\label{tab:ablation}
\small
\setlength{\tabcolsep}{3pt}
\renewcommand{\arraystretch}{1.12}
\begin{tabular*}{\textwidth}{@{\extracolsep{\fill}}ccrrrrrrrrr@{}}
\toprule
\raisebox{0.5em}[0pt][0pt]{PAM} & \raisebox{0.5em}[0pt][0pt]{PT} & \shortstack{PSNR\\(dB) $\uparrow$} & \shortstack{F-score\\(\%) $\uparrow$} & \raisebox{0.5em}[0pt][0pt]{CD $\downarrow$} & \shortstack{Surface Part\\IoU (\%) $\uparrow$} & \shortstack{Type F1\\(\%) $\uparrow$} & \shortstack{Parent F1\\(\%) $\uparrow$} & \shortstack{Axis error\\(rad) $\downarrow$} & \shortstack{Origin\\error $\downarrow$} & \shortstack{Range\\error $\downarrow$} \\
\midrule
$\times$ & $\times$ & 17.94 & 89.45 & 0.0236 & 58.16 & 65.09 & 85.38 & 0.2449 & 0.1653 & 0.1027 \\
$\times$ & $\checkmark$ & \textbf{17.95} & \textbf{89.50} & \textbf{0.0235} & 56.50 & 70.20 & 87.13 & 0.3592 & 0.1666 & \textbf{0.0926} \\
$\checkmark$ & $\times$ & 17.90 & 89.24 & 0.0244 & 63.99 & 83.87 & 86.94 & 0.2496 & \textbf{0.1361} & 0.0942 \\
$\checkmark$ & $\checkmark$ & 17.92 & 89.21 & 0.0251 & \textbf{66.42} & \textbf{84.40} & \textbf{91.86} & \textbf{0.2177} & 0.1381 & 0.0974 \\
\bottomrule
\end{tabular*}
\end{table*}

\subsubsection{Trajectory Collection at Varying Object Positions}
\label{sec:varying_positions}

\begin{figure}[t]
\centering
\includegraphics[width=\linewidth]{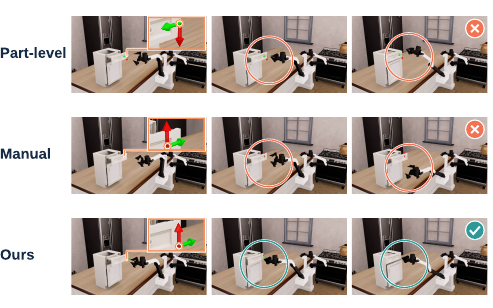}
\caption{\textbf{Trajectory collection at varying object positions.}
Each row shows an interaction sequence from left to right at the same sampled position. Insets show action frames, circles highlight interaction regions, and symbols indicate success or failure.}
\label{fig:varying_positions}
\end{figure}

\begin{figure}[t]
\centering
\includegraphics[width=\linewidth]{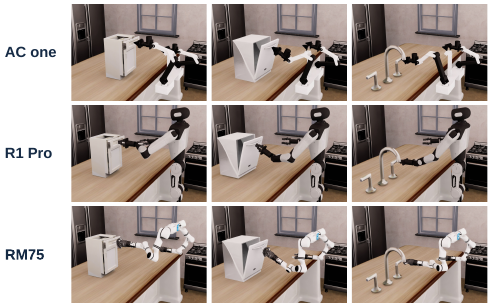}
\caption{\textbf{Cross-embodiment trajectory collection.}
Rows correspond to robots; columns show drawer, dishwasher, and faucet tasks. The robots share predicted affordances and action frames for each task.}
\label{fig:cross_embodiment}
\end{figure}

We further evaluate trajectory collection by randomly placing objects in a predefined range.
At the same sampled positions, we perform 300 total attempts per task and method.

Table~\ref{tab:interaction} shows that AffordArt achieves a higher SR (73.99\%) than the part-level (67.66\%) and manual (63.54\%) baselines.
Figure~\ref{fig:varying_positions} presents an example in which AffordArt completes the interaction while both baselines fail.
These results indicate that the generated affordances remain effective for trajectory collection as object positions vary.

\subsubsection{Cross-Embodiment Trajectory Collection}
\label{sec:cross_embodiment}

We also evaluate the generated affordances for trajectory collection on different robot platforms.
Using the same generated assets, affordances, and action frames, we conduct experiments with three robots: ARX AC one, Galaxea R1 Pro, and RealMan RM75.

Figure~\ref{fig:cross_embodiment} presents successful interactions on three example tasks, showing that the same predicted affordances and action frames can be reused for trajectory collection across different robot embodiments.

\subsection{Real-to-Sim-to-Real Trajectory Replay}
\label{sec:real_replay}

\begin{figure}[t]
\centering
\includegraphics[width=\linewidth]{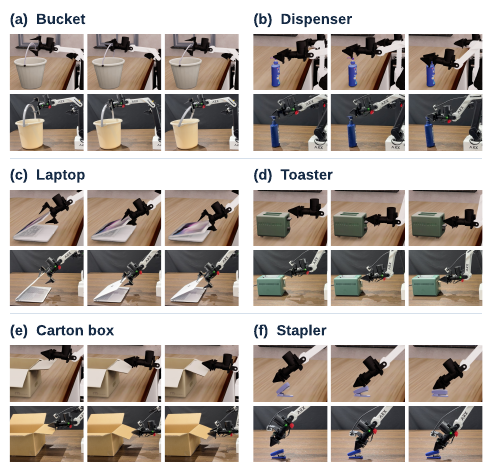}
\caption{\textbf{Real-to-sim-to-real trajectory replay.}
For each task, simulation (top) and real-world (bottom) execution sequences progress from left to right.}
\label{fig:real_replay}
\end{figure}

To assess the feasibility of our real-to-sim-to-real workflow, we conduct experiments across six real-object manipulation tasks.
For each object, we generate an articulated asset from a real RGB image and configure its scale, placement relative to the robot, and initial articulation to match the real setup.
We then select contact points from the generated affordance regions, collect 20 distinct successful simulation trajectories per task, and replay them on ARX AC one.

All 120 simulation trajectories are successfully replayed in the real world.
Figure~\ref{fig:real_replay} presents paired simulation and real-world execution sequences for the six tasks.
These results show that we can collect trajectories in simulation using our generated assets and directly replay them on real objects, enabling real-world interaction data collection without manually demonstrating each trajectory.

\subsection{Ablation Studies}
\label{sec:ablation}

To assess how PAM and part visual tokens (PT) affect part segmentation and kinematic prediction, we compare all four combinations of the two components under the same data split and evaluation protocol.

Table~\ref{tab:ablation} shows that the full model achieves the highest Surface Part IoU, joint type F1, and parent relation F1, together with the lowest axis direction error.
Compared with the configuration without either component, the PAM-only configuration improves Surface Part IoU from 58.16\% to 63.99\% and joint type F1 from 65.09\% to 83.87\%.
Adding PT to this configuration further improves Surface Part IoU by 2.43 percentage points and parent relation F1 by 4.92 percentage points.
Joint origin and range errors increase slightly, from 0.1361 to 0.1381 and from 0.0942 to 0.0974, respectively.
Geometry metrics remain similar across all four configurations.
These results indicate that PAM improves part segmentation and joint type prediction, while part visual tokens further improve part segmentation and parent relation prediction when combined with PAM.

\section{Conclusion}
\label{sec:conclusion}

In this work, we present AffordArt, a framework that generates interaction-ready articulated 3D assets with geometry, kinematic structure, and voxel-level prehensile and non-prehensile affordances from a single image, its 2D part masks, and the total part count. 
We introduce PAM to model inter-part relationships for kinematic prediction and fuse its part representations with voxel features to predict fine-grained affordances. 
Part visual tokens provide consistent part-level visual cues for both VAE encoding and conditional latent generation.
We also augment PartNet-Mobility assets with fine-grained 3D affordance annotations through a semi-automatic pipeline. 
Experiments show that AffordArt improves asset generation quality, while its generated affordances enable trajectory collection with broader contact coverage and support successful execution across object positions and robot embodiments.
We further demonstrate direct replay of complete simulation trajectories on real objects, enabling real-world interaction data collection without manually demonstrating each trajectory.

{
    \small
    \bibliographystyle{ieeenat_fullname}
    \bibliography{main}

@inproceedings{trellis,
  author = {Xiang, Jianfeng and Lv, Zelong and Xu, Sicheng and Deng, Yu and Wang, Ruicheng and Zhang, Bowen and Chen, Dong and Tong, Xin and Yang, Jiaolong},
  title = {{Structured 3D Latents for Scalable and Versatile 3D Generation}},
  booktitle = {Proceedings of the IEEE/CVF Conference on Computer Vision and Pattern Recognition (CVPR)},
  pages = {21469--21480},
  year = {2025},
}

@article{triposg,
  author = {Li, Yangguang and Zou, Zi-Xin and Liu, Zexiang and Wang, Dehu and Liang, Yuan and Yu, Zhipeng and Liu, Xingchao and Guo, Yuan-Chen and Liang, Ding and Ouyang, Wanli and Cao, Yan-Pei},
  title = {{TripoSG: High-Fidelity 3D Shape Synthesis using Large-Scale Rectified Flow Models}},
  journal = {IEEE Transactions on Pattern Analysis and Machine Intelligence},
  pages = {1--18},
  year = {2025},
  doi = {10.1109/TPAMI.2025.3633512},
}

@article{hunyuan3d21,
  author = {{Team Hunyuan3D} and Yang, Shuhui and Yang, Mingxin and Feng, Yifei and Huang, Xin and Zhang, Sheng and He, Zebin and Luo, Di and Liu, Haolin and Zhao, Yunfei and Lin, Qingxiang and Lai, Zeqiang and Yang, Xianghui and Shi, Huiwen and Zhao, Zibo and Zhang, Bowen and Yan, Hongyu and Wang, Lifu and Liu, Sicong and Zhang, Jihong and Chen, Meng and Dong, Liang and Jia, Yiwen and Cai, Yulin and Yu, Jiaao and Tang, Yixuan and Guo, Dongyuan and Yu, Junlin and Zhang, Hao and Ye, Zheng and He, Peng and Wu, Runzhou and Wei, Shida and Zhang, Chao and Tan, Yonghao and Sun, Yifu and Niu, Lin and Huang, Shirui and Zheng, Bojian and Liu, Shu and Chen, Shilin and Yuan, Xiang and Yang, Xiaofeng and Liu, Kai and Zhu, Jianchen and Chen, Peng and Liu, Tian and Wang, Di and Liu, Yuhong and Linus and Jiang, Jie and Huang, Jingwei and Guo, Chunchao},
  title = {{Hunyuan3D 2.1: From Images to High-Fidelity 3D Assets with Production-Ready PBR Material}},
  journal = {arXiv preprint arXiv:2506.15442},
  year = {2025},
}

@inproceedings{partcrafter,
  author = {Lin, Yuchen and Lin, Chenguo and Pan, Panwang and Yan, Honglei and Feng, Yiqiang and Mu, Yadong and Fragkiadaki, Katerina},
  title = {{PartCrafter: Structured 3D Mesh Generation via Compositional Latent Diffusion Transformers}},
  booktitle = {Advances in Neural Information Processing Systems},
  volume = {38},
  pages = {35387--35415},
  year = {2025},
}

@inproceedings{omnipart,
  author = {Yang, Yunhan and Zhou, Yufan and Guo, Yuan-Chen and Zou, Zi-Xin and Huang, Yukun and Liu, Ying-Tian and Xu, Hao and Liang, Ding and Cao, Yan-Pei and Liu, Xihui},
  title = {{OmniPart: Part-Aware 3D Generation with Semantic Decoupling and Structural Cohesion}},
  booktitle = {Proceedings of the SIGGRAPH Asia 2025 Conference Papers},
  pages = {1--12},
  year = {2025},
  doi = {10.1145/3757377.3763872},
}

@article{seg3dparts,
  author = {Lin, Jiantao and Chen, Meixi and Xu, Yingjie and Fu, Chenbo and Wu, Leyi and Chen, Hao and Li, Yinchuan and Chen, Ying-Cong},
  title = {{Seg3DParts: Segmentation-Grounded Controllable Part-Level 3D Generation}},
  journal = {arXiv preprint arXiv:2609.36918},
  year = {2026},
}

@inproceedings{partgen,
  author = {Chen, Minghao and Shapovalov, Roman and Laina, Iro and Monnier, Tom and Wang, Jianyuan and Novotny, David and Vedaldi, Andrea},
  title = {{PartGen: Part-level 3D Generation and Reconstruction with Multi-view Diffusion Models}},
  booktitle = {Proceedings of the IEEE/CVF Conference on Computer Vision and Pattern Recognition (CVPR)},
  pages = {5881--5892},
  year = {2025},
}

@inproceedings{partpacker,
  author = {Tang, Jiaxiang and Lu, Ruijie and Li, Zhaoshuo and Hao, Zekun and Li, Xuan and Wei, Fangyin and Song, Shuran and Zeng, Gang and Liu, Ming-Yu and Lin, Tsung-Yi},
  title = {{Efficient Part-level 3D Object Generation via Dual Volume Packing}},
  booktitle = {Advances in Neural Information Processing Systems},
  volume = {38},
  pages = {27115--27137},
  year = {2025},
  doi = {10.52202/085713-0914},
}

@article{xpart,
  author = {Yan, Xinhao and Xu, Jiachen and Li, Yang and Ma, Changfeng and Yang, Yunhan and Wang, Chunshi and Zhao, Zibo and Lai, Zeqiang and Zhao, Yunfei and Chen, Zhuo and Guo, Chunchao},
  title = {{X-Part: High Fidelity and Structure Coherent Shape Decomposition}},
  journal = {arXiv preprint arXiv:2509.08643},
  year = {2025},
}

@inproceedings{nap,
  author = {Lei, Jiahui and Deng, Congyue and Shen, William B and Guibas, Leonidas and Daniilidis, Kostas},
  title = {{NAP: Neural 3D Articulated Object Prior}},
  booktitle = {Advances in Neural Information Processing Systems},
  volume = {36},
  pages = {31878--31894},
  year = {2023},
}

@inproceedings{cage,
  author = {Liu, Jiayi and Tam, Hou In Ivan and Mahdavi-Amiri, Ali and Savva, Manolis},
  title = {{CAGE: Controllable Articulation GEneration}},
  booktitle = {Proceedings of the IEEE/CVF Conference on Computer Vision and Pattern Recognition (CVPR)},
  pages = {17880--17889},
  year = {2024},
}

@inproceedings{artformer,
  author = {Su, Jiayi and Feng, Youhe and Li, Zheng and Song, Jinhua and He, Yangfan and Ren, Botao and Xu, Botian},
  title = {{ArtFormer: Controllable Generation of Diverse 3D Articulated Objects}},
  booktitle = {Proceedings of the IEEE/CVF Conference on Computer Vision and Pattern Recognition (CVPR)},
  pages = {1894--1904},
  year = {2025},
}

@inproceedings{meshart,
  author = {Gao, Daoyi and Siddiqui, Yawar and Li, Lei and Dai, Angela},
  title = {{MeshArt: Generating Articulated Meshes with Structure-Guided Transformers}},
  booktitle = {Proceedings of the IEEE/CVF Conference on Computer Vision and Pattern Recognition (CVPR)},
  pages = {618--627},
  year = {2025},
}

@inproceedings{artilatent,
  author = {Chen, Honghua and Lan, Yushi and Chen, Yongwei and Pan, Xingang},
  title = {{ArtiLatent: Realistic Articulated 3D Object Generation via Structured Latents}},
  booktitle = {Proceedings of the SIGGRAPH Asia 2025 Conference Papers},
  pages = {1--11},
  year = {2025},
  doi = {10.1145/3757377.3763922},
}

@article{uniart,
  author = {Jin, Bu and Li, Weize and Gu, Songen and Zheng, Yupeng and Zheng, Yuhang and Zhou, Zhengyi and Yao, Yao},
  title = {{UniArt: Unified 3D Representation for Generating 3D Articulated Objects with Open-Set Articulation}},
  journal = {arXiv preprint arXiv:2511.21887},
  year = {2025},
}

@inproceedings{freeart3d,
  author = {Chen, Chuhao and Liu, Isabella and Wei, Xinyue and Su, Hao and Liu, Minghua},
  title = {{FreeArt3D: Training-Free Articulated Object Generation using 3D Diffusion}},
  booktitle = {Proceedings of the SIGGRAPH Asia 2025 Conference Papers},
  pages = {1--13},
  year = {2025},
  doi = {10.1145/3757377.3763845},
}

@inproceedings{singapo,
  author = {Liu, Jiayi and Iliash, Denys and Chang, Angel X. and Savva, Manolis and Mahdavi-Amiri, Ali},
  title = {{SINGAPO: Single Image Controlled Generation of Articulated Parts in Objects}},
  booktitle = {International Conference on Learning Representations},
  pages = {97511--97532},
  year = {2025},
}

@inproceedings{dipo,
  author = {Wu, Ruiqi and Wang, Xinjie and Liu, Liu and Guo, Chunle and Qiu, Jiaxiong and Li, Chongyi and Huang, Lichao and Su, Zhizhong and Cheng, Ming-Ming},
  title = {{DIPO: Dual-State Images Controlled Articulated Object Generation Powered by Diverse Data}},
  booktitle = {Advances in Neural Information Processing Systems},
  volume = {38},
  pages = {108665--108689},
  year = {2025},
  doi = {10.52202/085713-3623},
}

@article{pact,
  author = {Liu, Qingming and Yao, Xinyue and Zhang, Shuyuan and Deng, Yueci and Liu, Guiliang and Liu, Zhen and Jia, Kui},
  title = {{PAct: Part-Decomposed Single-View Articulated Object Generation}},
  journal = {arXiv preprint arXiv:2602.14965},
  year = {2026},
}

@inproceedings{monoart,
  author = {Li, Haitian and Xie, Haozhe and Xu, Junxiang and Wen, Beichen and Hong, Fangzhou and Liu, Ziwei},
  title = {{MonoArt: Progressive Structural Reasoning for Monocular Articulated 3D Reconstruction}},
  booktitle = {Computer Vision -- ECCV 2026},
  volume = {17035},
  series = {Lecture Notes in Computer Science},
  pages = {79--96},
  publisher = {Springer Nature Switzerland},
  year = {2026},
  doi = {10.1007/978-3-032-37464-6_5},
}

@inproceedings{articulateanything,
  author = {Le, Long and Xie, Jason and Liang, William and Wang, Hung-Ju and Yang, Yue and Ma, Yecheng Jason and Vedder, Kyle and Krishna, Arjun and Jayaraman, Dinesh and Eaton, Eric},
  title = {{Articulate-Anything: Automatic Modeling of Articulated Objects via a Vision-Language Foundation Model}},
  booktitle = {International Conference on Learning Representations},
  pages = {17578--17602},
  year = {2025},
}

@inproceedings{articulateanymesh,
  author = {Qiu, Xiaowen and Yang, Jincheng and Wang, Yian and Chen, Zhehuan and Wang, Yufei and Wang, Tsun-Hsuan and Xian, Zhou and Gan, Chuang},
  title = {{Articulate AnyMesh: Open-Vocabulary 3D Articulated Objects Modeling}},
  booktitle = {Proceedings of The 9th Conference on Robot Learning},
  volume = {305},
  series = {Proceedings of Machine Learning Research},
  pages = {4585--4606},
  publisher = {PMLR},
  year = {2025},
}

@inproceedings{urdfanything,
  author = {Li, Zhe and Bai, Xiang and Zhang, Jieyu and Wu, Zhuangzhe and Xu, Che and Li, Ying and Hou, Chengkai and Zhang, Shanghang},
  title = {{URDF-Anything: Constructing Articulated Objects with 3D Multimodal Language Model}},
  booktitle = {Advances in Neural Information Processing Systems},
  volume = {38},
  pages = {94974--95002},
  year = {2025},
}

@article{urdfanythingplus,
  author = {Wu, Zhuangzhe and Xin, Yue and Hou, Chengkai and Chen, Minghao and Lyu, Yaoxu and Zhang, Jieyu and Zhang, Shanghang},
  title = {{URDF-Anything+: End-to-End Generation for Simulation-Ready Articulated Assets}},
  journal = {arXiv preprint arXiv:2603.14010},
  year = {2026},
}

@inproceedings{physx3d,
  author = {Cao, Ziang and Chen, Zhaoxi and Pan, Liang and Liu, Ziwei},
  title = {{PhysX-3D: Physical-Grounded 3D Asset Generation}},
  booktitle = {Advances in Neural Information Processing Systems},
  volume = {38},
  pages = {93771--93784},
  year = {2025},
}

@inproceedings{physxanything,
  author = {Cao, Ziang and Hong, Fangzhou and Chen, Zhaoxi and Pan, Liang and Liu, Ziwei},
  title = {{PhysX-Anything: Simulation-Ready Physical 3D Assets from Single Image}},
  booktitle = {Proceedings of the IEEE/CVF Conference on Computer Vision and Pattern Recognition (CVPR)},
  pages = {5839--5848},
  year = {2026},
}

@article{physxomni,
  author = {Cao, Ziang and Liu, Yinghao and Li, Haitian and Yao, Runmao and Hong, Fangzhou and Chen, Zhaoxi and Pan, Liang and Liu, Ziwei},
  title = {{PhysX-Omni: Unified Simulation-Ready Physical 3D Generation for Rigid, Deformable, and Articulated Objects}},
  journal = {arXiv preprint arXiv:2605.21572},
  year = {2026},
}

@inproceedings{physforge,
  author = {Yang, Yunhan and Wang, Chunshi and Ye, Junliang and Li, Yang and Chen, Zanxin and Huang, Zehuan and Mu, Yao and Chen, Zhuo and Guo, Chunchao and Liu, Xihui},
  title = {{{P}hys{F}orge: Generating Physics-Grounded 3{D} Assets for Interactive Virtual World}},
  booktitle = {Proceedings of the 43rd International Conference on Machine Learning},
  volume = {306},
  pages = {146315--146324},
  year = {2026},
}

@inproceedings{real2code,
  author = {Mandi, Zhao and Weng, Yijia and Bauer, Dominik and Song, Shuran},
  title = {{Real2Code: Reconstruct Articulated Objects via Code Generation}},
  booktitle = {International Conference on Learning Representations},
  pages = {668--686},
  year = {2025},
}

@inproceedings{urdformer,
  author = {Chen, Zoey and Walsman, Aaron and Memmel, Marius and Mo, Kaichun and Fang, Alex and Fox, Dieter and Gupta, Abhishek},
  title = {{URDFormer: A Pipeline for Constructing Articulated Simulation Environments from Real-World Images}},
  booktitle = {Robotics: Science and Systems},
  year = {2024},
}

@article{infinitemobility,
  author = {Lian, Xinyu and Yu, Zichao and Liang, Ruiming and Wang, Yitong and Luo, Li Ray and Chen, Kaixu and Zhou, Yuanzhen and Tang, Qihong and Xu, Xudong and Lyu, Zhaoyang and Dai, Bo and Pang, Jiangmiao},
  title = {{Infinite Mobility: Scalable High-Fidelity Synthesis of Articulated Objects via Procedural Generation}},
  journal = {arXiv preprint arXiv:2503.13424},
  year = {2025},
}

@article{articraft,
  author = {Zhou, Matt and Li, Ruining and Lyu, Xiaoyang and Song, Zhaomou and Huang, Zhening and Zheng, Chuanxia and Rupprecht, Christian and Vedaldi, Andrea and Wu, Shangzhe},
  title = {{Articraft: An Agentic System for Scalable Articulated 3D Asset Generation}},
  journal = {arXiv preprint arXiv:2605.15187},
  year = {2026},
}

@inproceedings{affordancenet,
  author = {Deng, Shengheng and Xu, Xun and Wu, Chaozheng and Chen, Ke and Jia, Kui},
  title = {{3D AffordanceNet: A Benchmark for Visual Object Affordance Understanding}},
  booktitle = {Proceedings of the IEEE/CVF Conference on Computer Vision and Pattern Recognition (CVPR)},
  pages = {1778--1787},
  year = {2021},
}

@inproceedings{where2act,
  author = {Mo, Kaichun and Guibas, Leonidas J. and Mukadam, Mustafa and Gupta, Abhinav and Tulsiani, Shubham},
  title = {{Where2Act: From Pixels to Actions for Articulated 3D Objects}},
  booktitle = {Proceedings of the IEEE/CVF International Conference on Computer Vision (ICCV)},
  pages = {6813--6823},
  year = {2021},
}

@inproceedings{vatmart,
  author = {Wu, Ruihai and Zhao, Yan and Mo, Kaichun and Guo, Zizheng and Wang, Yian and Wu, Tianhao and Fan, Qingnan and Chen, Xuelin and Guibas, Leonidas and Dong, Hao},
  title = {{VAT-Mart: Learning Visual Action Trajectory Proposals for Manipulating 3D ARTiculated Objects}},
  booktitle = {International Conference on Learning Representations},
  year = {2022},
}

@inproceedings{affostruction,
  author = {Park, Chunghyun and Lee, Seunghyeon and Cho, Minsu},
  title = {{Affostruction: 3D Affordance Grounding with Generative Reconstruction}},
  booktitle = {Proceedings of the IEEE/CVF Conference on Computer Vision and Pattern Recognition (CVPR)},
  pages = {7435--7445},
  year = {2026},
}

@inproceedings{affordmatcher,
  author = {Vu, Nghia and Do, Tuong and Nguyen, Khang and Huang, Baoru and Le, Nhat and Nguyen, Binh Xuan and Tjiputra, Erman and Tran, Quang D. and Prakash, Ravi and Chiu, Te-Chuan and Nguyen, Anh},
  title = {{AffordMatcher: Affordance Learning in 3D Scenes from Visual Signifiers}},
  booktitle = {Proceedings of the IEEE/CVF Conference on Computer Vision and Pattern Recognition (CVPR)},
  pages = {2635--2644},
  year = {2026},
}

@inproceedings{affordgen,
  author = {Zhang, Jiawei and Hu, Kaizhe and Huang, Yingqian and Ju, Yuanchen and Xue, Zhengrong and Xu, Huazhe},
  title = {{AffordGen: Generating Diverse Demonstrations for Generalizable Object Manipulation with Affordance Correspondence}},
  booktitle = {Proceedings of the IEEE/CVF Conference on Computer Vision and Pattern Recognition (CVPR)},
  pages = {15966--15975},
  year = {2026},
}

@article{affordcraft,
  author = {Yang, Haoyun and Zhou, Xueyang and Xie, Ziyi and Chen, Yongchao},
  title = {{AffordCraft: Scalable Construction of Task-Ready Simulation Assets from Single Images}},
  journal = {arXiv preprint arXiv:2610.06643},
  year = {2026},
}

@inproceedings{articubot,
  author = {Wang, Yufei and Wang, Ziyu and Nakura, Mino and Bhowal, Pratik and Kuo, Chia-Liang and Chen, Yi-Ting and Erickson, Zackory and Held, David},
  title = {{ArticuBot: Learning Universal Articulated Object Manipulation Policy via Large Scale Simulation}},
  booktitle = {Robotics: Science and Systems (RSS)},
  year = {2025},
}

@article{embodiedreamer,
  author = {Wang, Boyuan and Meng, Xinpan and Wang, Xiaofeng and Zhu, Zheng and Ye, Angen and Wang, Yang and Yang, Zhiqin and Ni, Chaojun and Huang, Guan and Wang, Xingang},
  title = {{EmbodieDreamer: Advancing Real2Sim2Real Transfer for Policy Training via Embodied World Modeling}},
  journal = {arXiv preprint arXiv:2507.05198},
  year = {2025},
}

@article{centerart,
  author = {Mokhtar, Sassan and Chisari, Eugenio and Heppert, Nick and Valada, Abhinav},
  title = {{CenterArt: Joint Shape Reconstruction and 6-DoF Grasp Estimation of Articulated Objects}},
  journal = {arXiv preprint arXiv:2404.14968},
  year = {2024},
}

@inproceedings{gapartnet,
  author = {Geng, Haoran and Xu, Helin and Zhao, Chengyang and Xu, Chao and Yi, Li and Huang, Siyuan and Wang, He},
  title = {{GAPartNet: Cross-Category Domain-Generalizable Object Perception and Manipulation via Generalizable and Actionable Parts}},
  booktitle = {Proceedings of the IEEE/CVF Conference on Computer Vision and Pattern Recognition (CVPR)},
  pages = {7081--7091},
  year = {2023},
}

@inproceedings{humanoidgen,
  author = {Jing, Zhi and Yang, Siyuan and Ao, Jicong and Xiao, Ting and Jiang, Yu-Gang and Bai, Chenjia},
  title = {{HumanoidGen: Data Generation for Bimanual Dexterous Manipulation via LLM Reasoning}},
  booktitle = {Advances in Neural Information Processing Systems},
  volume = {38},
  pages = {156210--156256},
  year = {2025},
  doi = {10.52202/085713-5220},
}

@inproceedings{sapien,
  author = {Xiang, Fanbo and Qin, Yuzhe and Mo, Kaichun and Xia, Yikuan and Zhu, Hao and Liu, Fangchen and Liu, Minghua and Jiang, Hanxiao and Yuan, Yifu and Wang, He and Yi, Li and Chang, Angel X. and Guibas, Leonidas J. and Su, Hao},
  title = {{SAPIEN: A SimulAted Part-Based Interactive ENvironment}},
  booktitle = {Proceedings of the IEEE/CVF Conference on Computer Vision and Pattern Recognition (CVPR)},
  pages = {11097--11107},
  year = {2020},
}

@article{dinov2,
  author = {Oquab, Maxime and Darcet, Timoth{\'{e}}e and Moutakanni, Th{\'{e}}o and Vo, Huy V. and Szafraniec, Marc and Khalidov, Vasil and Fernandez, Pierre and Haziza, Daniel and Massa, Francisco and El-Nouby, Alaaeldin and Assran, Mahmoud and Ballas, Nicolas and Galuba, Wojciech and Howes, Russell and Huang, Po-Yao and Li, Shang-Wen and Misra, Ishan and Rabbat, Michael and Sharma, Vasu and Synnaeve, Gabriel and Xu, Hu and J{\'{e}}gou, Herv{\'{e}} and Mairal, Julien and Labatut, Patrick and Joulin, Armand and Bojanowski, Piotr},
  title = {{DINOv2: Learning Robust Visual Features without Supervision}},
  journal = {Transactions on Machine Learning Research},
  year = {2024},
}

@inproceedings{sam,
  author = {Kirillov, Alexander and Mintun, Eric and Ravi, Nikhila and Mao, Hanzi and Rolland, Chloe and Gustafson, Laura and Xiao, Tete and Whitehead, Spencer and Berg, Alexander C. and Lo, Wan-Yen and Dollar, Piotr and Girshick, Ross},
  title = {{Segment Anything}},
  booktitle = {Proceedings of the IEEE/CVF International Conference on Computer Vision (ICCV)},
  pages = {4015--4026},
  year = {2023},
}

@article{flexicubes,
  author = {Shen, Tianchang and Munkberg, Jacob and Hasselgren, Jon and Yin, Kangxue and Wang, Zian and Chen, Wenzheng and Gojcic, Zan and Fidler, Sanja and Sharp, Nicholas and Gao, Jun},
  title = {{Flexible Isosurface Extraction for Gradient-Based Mesh Optimization}},
  journal = {ACM Trans. Graph.},
  volume = {42},
  number = {4},
  pages = {37:1--37:16},
  year = {2023},
}

@inproceedings{flowmatching,
  author = {Lipman, Yaron and Chen, Ricky T. Q. and Ben-Hamu, Heli and Nickel, Maximilian and Le, Matt},
  title = {{Flow Matching for Generative Modeling}},
  booktitle = {International Conference on Learning Representations},
  year = {2023},
}

@inproceedings{kingma2014autoencoding,
  author = {Kingma, Diederik P. and Welling, Max},
  title = {{Auto-Encoding Variational Bayes}},
  booktitle = {International Conference on Learning Representations},
  year = {2014},
}

@article{ho2022classifierfree,
  author = {Ho, Jonathan and Salimans, Tim},
  title = {{Classifier-Free Diffusion Guidance}},
  journal = {arXiv preprint arXiv:2207.12598},
  year = {2022},
}

@inproceedings{loshchilov2019adamw,
  author = {Loshchilov, Ilya and Hutter, Frank},
  title = {{Decoupled Weight Decay Regularization}},
  booktitle = {International Conference on Learning Representations},
  year = {2019},
}
}

\end{document}